\pdfoutput=1
\documentclass[conference]{IEEEtran}
\IEEEoverridecommandlockouts
\usepackage{times}

\usepackage[numbers]{natbib}
\usepackage{multicol}
\usepackage[bookmarks=true]{hyperref}

\usepackage{graphicx}
\usepackage{booktabs}

\usepackage{flafter}
\usepackage[font=footnotesize,labelsep=colon]{caption}
\usepackage{amsmath,amssymb}

\begin{document}

\title{Feasibility Over Force: A Friction-Cone Wrench Representation for Tactile Dexterous Manipulation}

\author{\IEEEauthorblockN{Yihang Li\IEEEauthorrefmark{1}, Tianyu Sun\IEEEauthorrefmark{1}, Zhicheng Song, Sicheng Xuan, Shuo Jiang\IEEEauthorrefmark{2}, and Bin He}%
\thanks{\IEEEauthorrefmark{1}Equal contribution. \IEEEauthorrefmark{2}Corresponding author.}%
\thanks{This work is supported in part by the National Natural Science Foundation of China under Grants 62573321 and W2441018, and in part by the Shanghai Municipal Commission of Science and Technology under Grant 26YL1407700.}%
\thanks{Yihang Li, Tianyu Sun, Zhicheng Song, and Sicheng Xuan are with the Shanghai Research Institute for Intelligent Autonomous Systems and the National Key Laboratory of Autonomous Intelligent Unmanned Systems, Tongji University, Shanghai 200120, China.}%
\thanks{Shuo Jiang and Bin He are with the College of Electronic and Information Engineering, Tongji University, Shanghai 201804, China, and also with the Shanghai Research Institute for Intelligent Autonomous Systems and the National Key Laboratory of Autonomous Intelligent Unmanned Systems, Tongji University, Shanghai 200120, China (e-mail: jiangshuo@tongji.edu.cn).}}

\maketitle

\begin{abstract}
Dexterous manipulation requires tactile feedback to perceive and regulate physical contact. However, tactile sim-to-real reinforcement learning (RL) faces a clear trade-off: binary contact signals transfer easily yet discard directional force capability and slip boundaries, whereas high-fidelity force simulations preserve richer physics yet are costly to compute and sensitive to modeling and calibration errors. To bridge this gap, we introduce a physics-based tactile representation that shifts tactile modeling from exact instantaneous contact forces to object-centric \emph{task-relevant wrench feasibility}. Specifically, we construct Coulomb friction cones from contact geometry and friction parameters, and map them into an object-centric 6D Grasp Wrench Space (GWS) under normalized force budgets to characterize the feasible wrench set of the current contact configuration. We quantify the maximum feasible wrench magnitude along the task direction via linear programming to guide policy learning. By exploiting the scale invariance of frictional constraints, this representation reduces reliance on precise force calibration and is hypothesized to improve sim-to-real robustness. In strictly paired preliminary evaluations at a matched early budget, policies learned with this representation outperform the SimToolReal baseline across all metrics, boosting full 10-waypoint completion by $71.4\%$ relatively ($+10.42\,\text{pp}$) and reducing object drops by $8.33\,\text{pp}$.
\end{abstract}

\IEEEpeerreviewmaketitle

\section{Introduction}
\label{sec:intro}

\begin{figure*}[t]
    \centering
    \includegraphics[width=\textwidth, trim=17pt 11pt 14pt 10pt, clip]{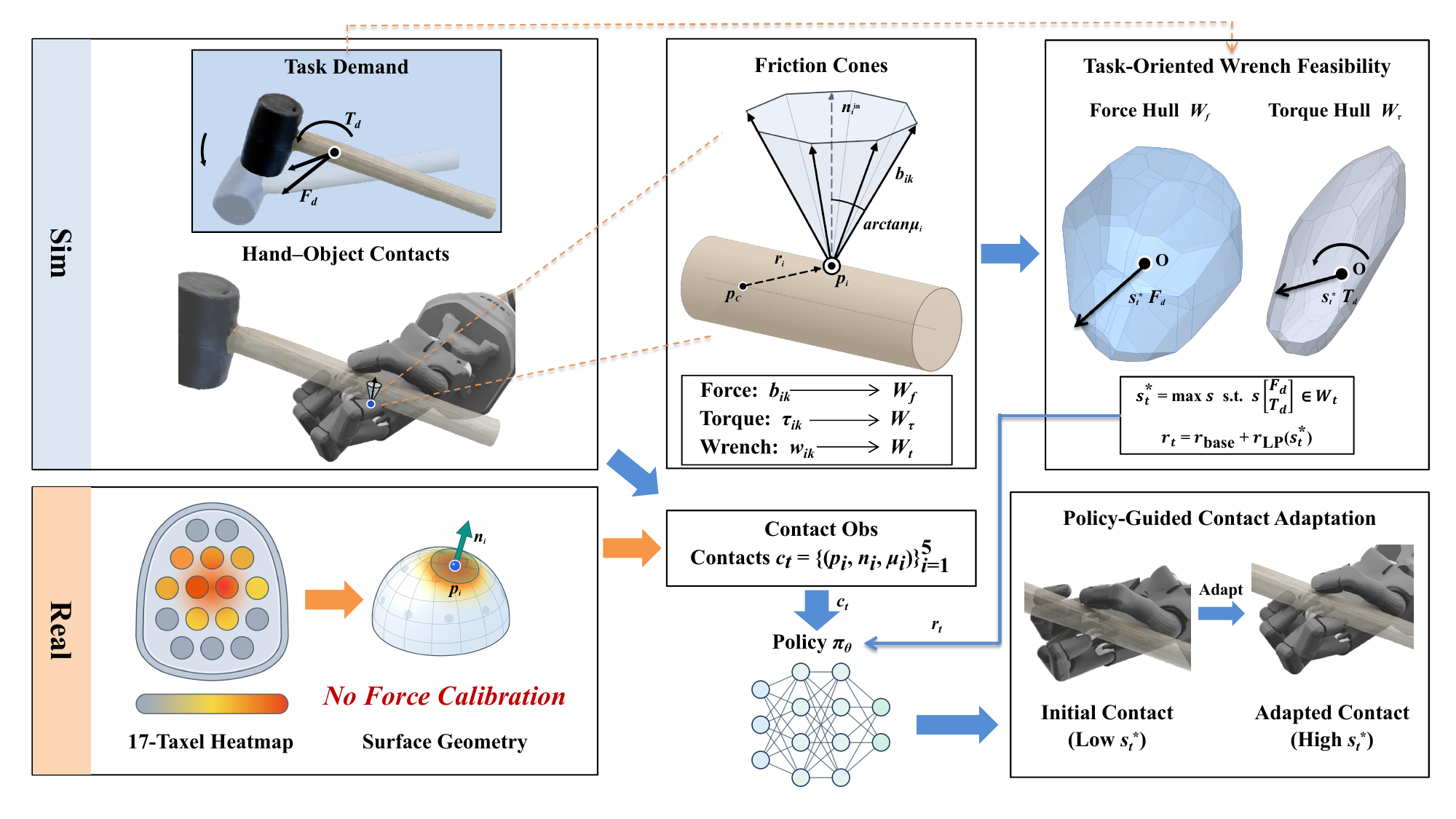}
    \caption{\textbf{Overview of our friction-cone wrench-feasibility tactile representation and its instantiation in RL.} In simulation (\textit{Sim}), active hand--object contacts are encoded into linearized Coulomb friction cones ($n_i^{\mathrm{in}}, b_{ik}, \arctan\mu_i$) and mapped into the normalized 6D feasible wrench set $\mathcal{W}_t$ (visualized via its force hull $\mathcal{W}_f$ and torque hull $\mathcal{W}_\tau$). Evaluating the radial extent of $\mathcal{W}_t$ along the task direction ($F_d, T_d$) yields the radial feasibility margin $s_t^\star$, which is used to construct the auxiliary reward $r_{\mathrm{LP}}$ during training. Both simulation and real-world 17-taxel magnetic tactile readings (\textit{Real}, via fingertip surface geometry with \textit{no force calibration}) produce the unified contact-geometry observation $c_t = \{(p_i, n_i, \mu_i)\}_{i=1}^5$ for policy $\pi_\theta$, driving contact adaptation from a low-$s_t^\star$ initial contact to a task-aligned high-$s_t^\star$ grasp.}
    \label{fig:overview}
\end{figure*}

Tactile sensing provides critical dynamical information for dexterous manipulation~\cite{fazeli2019see,yin2023rotating}. It captures local contact states when visual occlusion blocks the view during in-hand rotation or tool use. Massively parallel reinforcement learning (RL) in simulation enables scalable policy training across diverse objects~\cite{akinola2025tacsl}. This approach avoids the high time cost and hardware wear of direct physical training~\cite{akinola2025tacsl,sutanto2022supervised}. Yet tactile sim-to-real transfer faces a central question: \emph{how should we represent contact so that it preserves essential contact dynamics while transferring reliably to reality?}

One line of work simplifies touch into binary or coarse contact signals~\cite{liu2025vtdexmanip,qi2023general,yin2023rotating}. This simplification eases sim-to-real transfer at the cost of physical detail. Binary signals strip away critical contact dynamics. They cannot indicate proximity to slip boundaries~\cite{johansson2009coding,li2020review} or reflect the directional wrench capability of a grasp~\cite{bicchi2000robotic}. As a result, the policy lacks physical guidance to regulate forces and torques as task demands change~\cite{billard2019trends}.

Another line of work uses high-fidelity tactile simulation to retain rich contact dynamics~\cite{akinola2025tacsl,dang2026hydroshear,si2022taxim,wang2022tacto}. Typical forms include continuous forces, pressure maps, and visuotactile images. However, detailed tactile simulation is both fragile and slow. Modeling errors in soft contact dynamics or sensor calibration shifts readily degrade transfer performance~\cite{akinola2025tacsl,wang2022tacto}. Fine tactile simulation also creates a computational bottleneck for massively parallel RL~\cite{akinola2025tacsl}.

Resolving this tension requires rethinking what tactile representation a manipulation policy actually needs. Dexterous manipulation of rigid objects aims to drive 6D pose transitions~\cite{chen2023visual,kedia2026simtoolreal,yin2023rotating}. Achieving a target motion does not require matching a unique profile of instantaneous contact forces~\cite{murray1994mathematical}. Instead, success depends on whether the current contact configuration can generate wrenches along the task direction. Under Coulomb friction, contact stability is governed by contact geometry and force ratios rather than exact force magnitudes~\cite{murray1994mathematical}. Scaling forces up or down does not change the friction limits. Modeling a feasible friction cone range instead of regressing exact contact forces is therefore theoretically more robust. It avoids sensitivity to sensor force calibration errors and force distribution shifts across domains. Based on this insight, we formulate our central hypothesis: \emph{representing touch through wrench feasibility along the task direction rather than instantaneous contact forces guides adaptive contact adjustment while improving sim-to-real robustness}.

To test this hypothesis, we develop a tactile representation and policy-learning method grounded in wrench feasibility (Fig.~\ref{fig:overview}). Specifically, we model local mechanical constraints at each contact using Coulomb friction cones~\cite{murray1994mathematical} and, combined with hand--object contact geometry, construct an object-centric 6D Grasp Wrench Space (GWS) under normalized force budgets~\cite{ferrari1992planning} to explicitly characterize the directional force-and-torque generation range of the current contact configuration. We further evaluate the maximum normalized wrench magnitude attainable within this feasible set along the task direction induced by the target object pose~\cite{li1988task}, quantifying the mechanical compatibility between the contact configuration and the manipulation objective. Used as an auxiliary RL reward, this metric guides the policy to adaptively adjust its contact configuration in accordance with task demands.

\section{Related Work}

\label{sec:related_work}

\subsection{Binary Contact Feedback for Dexterous Manipulation}

Tactile feedback provides hand--object contact states and local interaction cues that play a critical role in learning dexterous manipulation policies. To reduce tactile simulation complexity and facilitate sim-to-real transfer, a number of works adopt binary or discretized contact representations. \citet{yin2023rotating} equip a dexterous hand with distributed binary tactile sensors to achieve multi-axis in-hand object rotation without visual feedback. \citet{qi2023general} further integrate discretized contact signals with vision and proprioception, improving the generalization of in-hand rotation policies across diverse objects. \citet{liu2025vtdexmanip} demonstrate the effectiveness of sparse binary tactile feedback across a range of dexterous manipulation tasks via visuotactile pretraining. Although such simplified representations reduce reliance on accurate sensor modeling, they primarily capture contact occurrence and spatial distribution without explicitly encoding contact-mechanics constraints, making it difficult to directly characterize the wrench-generation capability of a contact configuration along task-specific directions.

\subsection{High-Fidelity Tactile Simulation and Learning}

High-fidelity tactile simulation aims to reproduce real-world contact mechanics and sensor responses to support policy learning with rich tactile feedback. TACTO~\cite{wang2022tacto} and Taxim~\cite{si2022taxim} model the response of vision-based tactile sensors to synthesize high-resolution tactile images. TacSL~\cite{akinola2025tacsl} further introduces GPU-accelerated parallel tactile simulation for efficient generation of tactile images and contact force distributions, and leverages asymmetric actor-critic training and teacher-student distillation to facilitate sim-to-real policy transfer. More recently, HydroShear~\cite{dang2026hydroshear} explicitly models stick-slip transitions and path-dependent shear forces, advancing the fidelity of tactile simulation for complex contact dynamics. Despite notable progress in tactile simulation and policy transfer, the sim-to-real performance of these methods remains sensitive to modeling accuracy in both contact dynamics and sensor response.

\section{Method}
\label{sec:method}

To test our central hypothesis, we construct a physics-grounded tactile representation based on wrench feasibility and instantiate it within a goal-conditioned RL framework. First, we adopt the object-centric manipulation paradigm of SimToolReal~\cite{kedia2026simtoolreal}, formulating dexterous manipulation as goal-conditioned object pose tracking (Sect.~\ref{sec:framework}). Second, we construct a friction-cone wrench-feasibility representation and quantify the mechanical compatibility between the contact configuration and the manipulation objective (Sect.~\ref{sec:contact_learning}). Finally, we design a calibration-free sim-to-real realization of this representation for physical tactile hardware (Sect.~\ref{sec:sim2real}).

\subsection{Object-Centric Manipulation Framework}
\label{sec:framework}

We adopt the object-centric manipulation paradigm of SimToolReal~\cite{kedia2026simtoolreal}, unifying diverse dexterous tool-manipulation tasks as goal-pose reaching in $\mathrm{SE}(3)$. By procedurally generating tools with varying geometries and mass distributions and randomly sampling target poses, we train a goal-conditioned policy that generalizes across tools and outputs robot actions $a_t$ at each timestep $t$:

\begin{equation}
a_t = \pi_\theta(s_t, o_t, \phi, g_t),
\label{eq:policy_def}
\end{equation}
where the policy takes as input the robot proprioceptive state $s_t$, the current object pose $o_t$, the 3D bounding box of the graspable region $\phi$, and the target pose $g_t \in \mathrm{SE}(3)$, and employs an LSTM to model interaction history for implicitly inferring unobserved geometric and dynamical properties of the object.

For reward design, translational and rotational errors are jointly measured by the maximum Euclidean distance across four corresponding object keypoints~\cite{kedia2026simtoolreal}:
\begin{equation}
d(o_t, g_t) = \max_{i=1,\dots,4} \| o_{t,i} - g_{t,i} \|_2,
\label{eq:pose_dist}
\end{equation}
where $o_{t,i}$ and $g_{t,i}$ denote the positions of the $i$-th keypoint at the current and target poses, respectively.

The base reward comprises motion regularization $r_{\mathrm{smooth}}$, a grasping reward $r_{\mathrm{grasp}}$, and a goal-pose reaching reward $r_{\mathrm{goal}}$ gated by the grasp indicator $\mathbb{I}_{\mathrm{grasped}}$:
\begin{equation}
r_{\mathrm{base}} = r_{\mathrm{smooth}} + r_{\mathrm{grasp}} + \mathbb{I}_{\mathrm{grasped}}\, r_{\mathrm{goal}}.
\label{eq:base_reward}
\end{equation}

The policy is trained via massively parallel reinforcement learning using the Split and Aggregate Policy Gradients (SAPG) algorithm~\cite{singla2024sapg} with an asymmetric actor-critic architecture~\cite{pinto2018asymmetric}. Building upon this object-centric backbone, we introduce our wrench-feasibility tactile representation and instantiate it within policy learning below.

\subsection{Friction-Cone Wrench-Feasibility Tactile Representation}
\label{sec:contact_learning}

\noindent\textbf{Scale-Invariant Local Contact Representation.}
In rigid-object manipulation, task progress depends on the object's state transition rather than reproducing exact instantaneous contact forces. Under the Coulomb friction model~\cite{murray1994mathematical}, the admissible contact force $f_i \in \mathbb{R}^3$ at contact $i$ is constrained purely by surface direction and friction ratio, defining a friction cone:
\begin{equation}
\mathcal{C}_i = \left\{\, f_i \in \mathbb{R}^3 \;\middle|\; f_{i,\mathrm{n}} \ge 0,\;\; \|f_{i,\mathrm{t}}\|_2 \le \mu_i f_{i,\mathrm{n}} \,\right\},
\label{eq:friction_cone}
\end{equation}
where $f_{i,\mathrm{n}}$ and $f_{i,\mathrm{t}}$ denote the normal and tangential force components. Crucially, $\mathcal{C}_i$ is invariant to positive scalar rescaling ($\alpha f_i \in \mathcal{C}_i$ for any $\alpha > 0$ whenever $f_i \in \mathcal{C}_i$): capturing the cone requires only contact geometry and friction, not raw force magnitudes, thereby reducing direct sensitivity to force-scale calibration errors.

Specifically, for each fingertip $i \in \{1, \dots, 5\}$, we extract its binary contact indicator $m_i \in \{0, 1\}$, world-frame contact position $p_i \in \mathbb{R}^3$, unit outward contact normal $n_i^{\mathrm{w}} \in \mathbb{R}^3$ (pointing from the object surface toward the fingertip), and friction coefficient $\mu_i$. We transform both the contact position and normal into the object coordinate frame anchored at the object's center of mass (CoM) $p_C$ with orientation $R \in \mathrm{SO}(3)$, directly aligning the contact geometry with net force and torque generation on the object:
\begin{equation}
r_i = R^\top (p_i - p_C), \qquad n_i = R^\top n_i^{\mathrm{w}}.
\label{eq:com_contact_transform}
\end{equation}
Each fingertip is encoded as an 8D vector (zeroed when inactive), and stacking all five fingertips forms a 40D contact-geometry representation $c_t = [c_{t,1}^\top, \dots, c_{t,5}^\top]^\top \in \mathbb{R}^{40}$ appended to the base observation in Eq.~\eqref{eq:policy_def}:
\begin{equation}
c_{t,i} = m_i \big[\, 1,\; r_i^\top,\; n_i^\top,\; \mu_i \,\big]^\top \in \mathbb{R}^8,
\label{eq:per_finger_contact}
\end{equation}
\begin{equation}
a_t = \pi_\theta(s_t, o_t, \phi, g_t, c_t).
\label{eq:policy_with_contact}
\end{equation}
Without storing raw force magnitudes, $c_t$ serves as a minimal sufficient geometric representation to reconstruct every active friction cone and its corresponding contact wrenches.

\noindent\textbf{Normalized 6D Wrench-Feasibility Set.}
Because multiple distinct multi-finger force distributions can realize the same object motion~\cite{murray1994mathematical}, local per-finger contacts alone do not reveal whether fingers cooperatively afford the forces and torques required by a task. We therefore lift $c_t$ from local contacts to an object-centric Grasp Wrench Space (GWS)~\cite{ferrari1992planning} that represents the entire set of mechanically feasible wrenches. For each active fingertip $i \in \mathcal{A}_t = \{i \in \{1,\dots,5\} \mid m_i = 1\}$, we inner-approximate $\mathcal{C}_i$ by a $K=8$-sided polyhedral cone with unit inward normal $n_i^{\mathrm{in}} = -n_i$ and orthonormal tangent basis $(t_{i1}, t_{i2})$, mapping each unit cone-edge force $b_{ik}$ to a 6D primitive wrench $w_{ik}$ about the CoM:
\begin{equation}
\begin{aligned}
b_{ik} &= \frac{n_i^{\mathrm{in}} + \mu_i \big(\cos\phi_k\, t_{i1} + \sin\phi_k\, t_{i2}\big)}{\sqrt{1 + \mu_i^2}}, \\
w_{ik} &= \begin{bmatrix} b_{ik} \\ (r_i \times b_{ik}) / L_c \end{bmatrix} \in \mathbb{R}^6,
\end{aligned}
\label{eq:primitive_wrenches}
\end{equation}
where $\phi_k = 2\pi k / K$ ($k \in \{0,\dots,K-1\}$) and $L_c$ scales torque relative to force. Rather than relying on absolute actuator or sensor force limits, we impose independent normalized unit force budgets per fingertip, yielding a normalized feasible wrench set independent of measured force magnitudes:
\begin{equation}
\mathcal{W}_t = \left\{\, \sum_{i \in \mathcal{A}_t} \sum_{k=0}^{K-1} \lambda_{ik} w_{ik} \;\middle|\; \begin{array}{@{}l@{}} \lambda_{ik} \ge 0,\; \forall i \in \mathcal{A}_t,\, k, \\ \sum_{k=0}^{K-1} \lambda_{ik} \le 1,\; \forall i \in \mathcal{A}_t \end{array} \,\right\}.
\label{eq:gws_set}
\end{equation}
Thus, $\mathcal{W}_t$ characterizes the directional force-and-torque generation range of the current contact configuration under a common normalized force budget.

\noindent\textbf{Task-Aligned Readout and RL Instantiation.}
To connect this representation with a specific manipulation goal~\cite{li1988task}, we evaluate the radial extent of $\mathcal{W}_t$ along a unit 6D task wrench direction $d_t$ induced by the current object pose error. The translational component uses CoM error $\Delta p_C = p_{C^\star} - p_C$ (saturated at $\delta_p$ so large translations do not dominate rotation), while the rotational component uses $e_R = 2\,\mathrm{sign}(q_{e,w})\,\mathrm{vec}(q_e) \in \mathbb{R}^3$ from relative quaternion $q_e = q^\star \otimes q^{-1}$ scaled by $\delta_R$:
\begin{equation}
\begin{aligned}
F_d &= \begin{cases}
R^\top (\Delta p_C / \delta_p), & \|\Delta p_C\|_2 \le \delta_p, \\
R^\top (\Delta p_C / \|\Delta p_C\|_2), & \|\Delta p_C\|_2 > \delta_p,
\end{cases} \\
T_d &= R^\top \frac{e_R}{\delta_R}, \qquad
d_t = \frac{[F_d^\top,\; T_d^\top]^\top}{\left\|[F_d^\top,\; T_d^\top]^\top\right\|_2} \in \mathbb{S}^5.
\end{aligned}
\label{eq:task_direction}
\end{equation}
We then read out the maximum normalized wrench magnitude attainable in $\mathcal{W}_t$ along $d_t$ via a linear program (LP):
\begin{equation}
\begin{aligned}
& s_t^\star = \max_{s \ge 0,\; \{\lambda_{ik}\}} \; s \\
& \begin{aligned}
  \text{s.t.}\;\; & \sum_{i \in \mathcal{A}_t} \sum_{k=0}^{K-1} \lambda_{ik} w_{ik} = s\, d_t, \\
  & \sum_{k=0}^{K-1} \lambda_{ik} \le 1, \quad \forall i \in \mathcal{A}_t, \\
  & \lambda_{ik} \ge 0, \quad \forall i \in \mathcal{A}_t,\; k \in \{0, \dots, K-1\}.
\end{aligned}
\end{aligned}
\label{eq:radial_lp}
\end{equation}
Geometrically, $s_t^\star \ge 0$ is the furthest intersection of the task ray $\mathbb{R}_+ d_t$ with the boundary of $\mathcal{W}_t$, directly measuring the mechanical compatibility between the contact configuration and the goal.

While $c_t$ exposes the contact geometry to the policy, discovering high-feasibility contact reconfigurations purely from sparse task rewards in RL is sample-inefficient. To guide contact adaptation during training, we map the task-aligned wrench feasibility measure $s_t^\star$ into a bounded auxiliary reward:
\begin{equation}
r_{\mathrm{LP}} = w_{\mathrm{LP}}\, \gamma(o_t, g_t)\, \psi(s_t^\star), \qquad r_t = r_{\mathrm{base}} + r_{\mathrm{LP}},
\label{eq:lp_reward}
\end{equation}
where $w_{\mathrm{LP}} > 0$ scales the signal, $\psi(\cdot)$ is a bounded monotonic shaping function ($\psi(0)=0$ when $\mathcal{A}_t=\emptyset$ or pose error vanishes), and $\gamma(o_t, g_t) \in [0,1]$ attenuates the signal under large pose deviations or unlifted contacts to suppress interference from tabletop support.
To sustain massively parallel RL without per-environment solver overhead, we solve Eq.~\eqref{eq:radial_lp} across thousands of environments using a GPU-batched two-phase simplex solver with FP64 KKT verification and CPU fallback for rare unverified cases.

\subsection{Hardware-Compatible Representation Realization}
\label{sec:sim2real}

\noindent\textbf{Object-Centric Deployment Architecture.}

Following SimToolReal~\cite{kedia2026simtoolreal}, our representation is designed for zero-shot transfer to a UR10e arm with a Shadow Dexterous Hand executing closed-loop joint-position control. At test time, 6-DoF object pose and graspable-region geometry are estimated from RGB-D observations and combined with proprioception and target pose to form the base observation, while physics randomization, observation noise, and action latency are applied in simulation to bridge the sim-to-real gap.

\noindent\textbf{Calibration-Free Tactile Geometry Extraction.}

The Shadow Hand carries Hall-effect magnetic tactile fingertips (Shadow Tactile Fingertip, STF) with 17 taxels per fingertip. Whereas calibrating exact 3D contact force magnitudes on magnetic elastomer sensors is prone to drift and nonlinearity, estimating contact state and location from taxel response patterns---and inferring surface normals from known fingertip geometry---is substantially more stable. Transforming these contact points and normals into the estimated CoM frame via forward kinematics directly realizes our scale-invariant representation without force calibration. For friction coefficients $\mu_i$, which are difficult to measure online, we apply domain randomization during training and supply nominal approximate values at deployment, yielding a 40D contact-geometry observation $c_t$ consistent across simulation and reality.

\section{Preliminary Experiments}
\label{sec:experiments}

\subsection{Matched-Budget Paired Simulation Evaluation}
\label{sec:exp_paired}

To preliminarily test our friction-cone wrench-feasibility tactile representation, we conduct a strictly paired evaluation within the massively parallel SimToolReal simulation framework~\cite{kedia2026simtoolreal}. We compare policies instantiated with our representation---observing the 40-dimensional contact geometry $c_t$ and guided by its task-aligned wrench-feasibility readout $r_{\mathrm{LP}}$---against the SimToolReal baseline under identical training configurations. To ensure a fair early-stage comparison prior to full convergence, both policies are evaluated at the exact same training budget (epoch $32{,}000$, corresponding to $1.26\times 10^{10}$ environment steps) across 144 paired episodes spanning 9 evaluation seeds (16 parallel environments per seed). Each paired episode shares identical initial states and a sequential 10-waypoint $\mathrm{SE}(3)$ target trajectory, with a $7.5\,\text{cm}$ keypoint distance threshold for waypoint completion.

\begin{table}[t]
\centering
\caption{\textbf{Preliminary paired evaluation on tool manipulation.}}
\label{tab:prelim_paired}
\setlength{\tabcolsep}{5pt}
\renewcommand{\arraystretch}{1.15}
\begin{tabular}{lccc}
\toprule
Metric & Baseline & \textbf{Ours} & $\Delta$ \\
\midrule
Waypoint Progress (@7.5\,cm) $\uparrow$ & 28.54\% & \textbf{38.54\%} & +10.00\,pp \\
Full 10-Waypoint Success $\uparrow$     & 14.58\% & \textbf{25.00\%} & +10.42\,pp \\
Conditional Retention $\uparrow$        & 84.36\% & \textbf{90.75\%} & +6.39\,pp  \\
Object Drop Rate $\downarrow$           & 61.11\% & \textbf{52.78\%} & --8.33\,pp \\
Mean Time / Waypoint (s) $\downarrow$   & 1.977   & \textbf{1.896}   & --0.081\,s \\
\bottomrule
\end{tabular}
\end{table}

Table~\ref{tab:prelim_paired} summarizes the quantitative paired evaluation results. At the matched early training checkpoint, our method consistently outperforms the baseline across all five metrics. Specifically, overall waypoint progress increases from $28.54\%$ to $38.54\%$ ($+10.00\,\text{pp}$), while full 10-waypoint trajectory completion rises from $14.58\%$ ($21/144$) to $25.00\%$ ($36/144$), a relative improvement of $71.4\%$. Moreover, our contact-mechanics-guided policy exhibits markedly stronger contact stability: conditional waypoint retention (the probability of reaching the next waypoint given that the previous waypoint was reached) improves from $84.36\%$ to $90.75\%$ ($+6.39\,\text{pp}$), and the object drop rate decreases from $61.11\%$ to $52.78\%$ ($-8.33\,\text{pp}$), while achieving slightly faster per-waypoint reaching ($1.896\,\text{s}$ vs.\ $1.977\,\text{s}$).

\begin{figure}[t]
\centering
\includegraphics[width=\columnwidth]{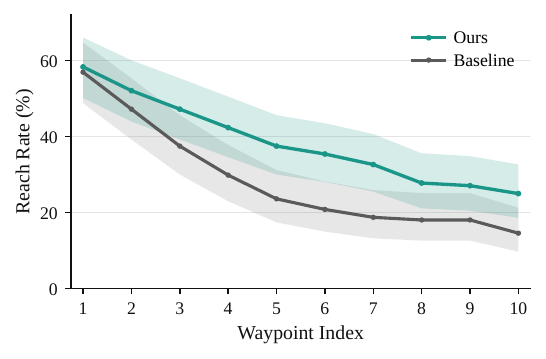}
\caption{\textbf{Cumulative reach rate across sequential goal waypoints.} Results are averaged over 144 paired episodes across 9 seeds at matched training epoch $32{,}000$ ($7.5\,\text{cm}$ threshold), with shaded bands denoting 95\% Wilson score confidence intervals.}
\label{fig:waypoint_survival}
\end{figure}

To further diagnose where these gains originate, Fig.~\ref{fig:waypoint_survival} plots the cumulative reach rate from waypoint 1 through waypoint 10 alongside 95\% Wilson score confidence intervals. Notably, both policies perform comparably at waypoint 1 ($58.33\%$ vs.\ $56.94\%$, $+1.39\,\text{pp}$), indicating similar initial grasping and lifting capability. However, as the target pose changes sequentially across waypoints 2--10, the baseline degrades sharply due to contact loss and slippage, whereas our policy maintains a substantially higher reach rate---widening the margin to $+14.58\,\text{pp}$ at waypoint 6 ($35.42\%$ vs.\ $20.83\%$) and sustaining a $+10.42\,\text{pp}$ lead through waypoint 10 ($25.00\%$ vs.\ $14.58\%$). This widening gap over sequential horizons directly supports our core hypothesis: guiding RL with task-relevant wrench feasibility encourages contact configurations that remain mechanically viable under shifting task demands, reducing mid-trajectory slips and drops. We note that these results represent an early-stage, pre-convergence proof of concept; full-horizon convergence, tighter pose tolerances, systematic ablations, and physical sim-to-real evaluation remain part of our ongoing work.

\section{Conclusion and Future Work}
\label{sec:conclusion}

\noindent\textbf{Conclusions.}
We presented a contact-mechanics-constrained tactile RL method that shifts the role of touch from exact instantaneous forces to object-centric \emph{task-relevant wrench feasibility}. Our Stage-1 study establishes two main conclusions. First, task-relevant wrench feasibility serves as an effective physical inductive bias without raw force magnitudes or high-fidelity tactile force simulation: reconstructing Coulomb friction cones from local contact geometry $c_t$ and shaping learning via the online 6D GWS radial LP reward $r_{\mathrm{LP}}$ outperforms the SimToolReal baseline across all metrics at a matched early budget (epoch $32{,}000$), boosting full 10-waypoint completion by $71.4\%$ relatively ($+10.42\,\text{pp}$) and reducing object drops by $8.33\,\text{pp}$. Second, these gains arise primarily from sequential contact stability and adaptation rather than initial grasping: while both policies perform comparably at waypoint 1 ($+1.39\,\text{pp}$), our advantage widens across waypoints 2--10 (peaking at $+14.58\,\text{pp}$ at waypoint 6) alongside a $+6.39\,\text{pp}$ gain in conditional retention, confirming that wrench-feasibility guidance encourages contact configurations with higher mechanical margins that suppress mid-trajectory slips and drops.

\noindent\textbf{Stage-2 Plan.}
Our Stage-2 work will focus on two priorities. First, \emph{full-horizon convergence and ablations}: we will train policies to convergence, evaluate them under tighter pose tolerances, and conduct controlled comparisons across no-tactile, binary-contact, continuous-force, geometry-only ($c_t$), reward-only ($r_{\mathrm{LP}}$), and full variants to assess different tactile representations and isolate each component's contribution. Second, \emph{sim-to-real validation}: we will evaluate zero-shot policy transfer across unseen physical tools on our UR10e and Shadow Dexterous Hand platform, and investigate the robustness of the proposed tactile representation to force calibration errors.

\clearpage
\bibliographystyle{plainnat}
\bibliography{references}

\end{document}